\documentclass[conference]{IEEEtran}
\IEEEoverridecommandlockouts
\usepackage{cite}
\usepackage{amsmath,amssymb,amsfonts}
\usepackage{dsfont}
\usepackage{algorithmic}
\usepackage{graphicx}
\usepackage{textcomp}
\usepackage{xcolor}
\newtheorem{lemma}{Lemma}

\newtheorem{assumption}{Assumption}

\newtheorem{corollary}{Corollary}

\allowdisplaybreaks

\newcommand{\bX}{\mathbf{X}}

\newcommand{\bt}{\mathbf{t}}

\newcommand{\Ind}{\mathds{1}}

\def\BibTeX{{\rm B\kern-.05em{\sc i\kern-.025em b}\kern-.08em
    T\kern-.1667em\lower.7ex\hbox{E}\kern-.125emX}}
\begin{document}

\title{Conformal Inference on the Number of Changepoints with
Corrupted Observations\\
}

\author{

\IEEEauthorblockN{
Seunghun Yu\textsuperscript{1},
Meiyi Zhu\textsuperscript{2},
Joonhyuk Kang\textsuperscript{1},
and Osvaldo Simeone\textsuperscript{2}
}
\IEEEauthorblockA{
\textsuperscript{1}Department of Electrical Engineering,
KAIST, Daejeon, South Korea\\
\textsuperscript{2}Institute for Intelligent Networked Systems,
Northeastern University London, London, U.K.\\
Email: sh0703.yu@kaist.ac.kr, me.zhu@northeastern.edu, jkang@kaist.ac.kr, o.simeone@northeastern.edu
}
}

\maketitle

\begin{abstract}
Detecting changes in the statistical behavior of a system is a core problem in monitoring, where the number of changes is often unknown.
The Conformal LOwer bound on Changepoint Count (CLOCC) scheme returns a lower bound on this number with a finite-sample, distribution-free guarantee.
Real sequences, however, frequently contain outliers that replace a random fraction of the samples.
While the guarantee of CLOCC is preserved under corruption, the bound can fall below the true number of changepoints, since corruption weakens the evidence needed to rule out smaller counts.
This paper proposes weighted CLOCC (W-CLOCC), which downweights observations with high classifier uncertainty and is proved to retain the guarantee of CLOCC.
Since the fraction of corrupted samples is typically unknown, meta-learning W-CLOCC (MW-CLOCC) further fine-tunes the uncertainty model so that no knowledge of this fraction is needed.
Experiments on CIFAR-100 show that both methods substantially increase the probability that the bound equals the true number of changepoints when many samples are corrupted, while maintaining the target coverage.
\end{abstract}

\section{Introduction}
Changepoint analysis provides a principled framework for detecting and locating changes in the probability distribution of a data sequence~\cite{truong2020selective,aminikhanghahi2017survey}.
Examples of applications include network traffic monitoring, intrusion detection, target detection in sensor networks, and fault diagnosis for robotic systems, where a detected change typically requires a response, such as rerouting traffic, isolating a compromised host, or stopping a faulty robot~\cite{levyleduc2009detection,tartakovsky2006novel,rovatsos2019quickest,khalastchi2018fault}.
Since such responses can be costly, the output of changepoint analysis must be accompanied by statistical reliability guarantees rather than reported as a point estimate~\cite{kiyani2025decision}.

Conformal changepoint localization (CONCH) provides such guarantees by returning a set of candidate locations that contains the true changepoint with a user-specified probability, without parametric assumptions on the data~\cite{hore2026conformal}.
Weighted CONCH (W-CONCH) further keeps this set informative when the observations are corrupted, by downweighting observations with high classifier uncertainty~\cite{yu2026conformal}.
A key limitation of both methods is that they assume a single changepoint, whereas in many applications the sequence may undergo several changes and their number is unknown.
In such settings, the number of changes must be inferred first, since each change requires its own response.

Classical methods infer the number of changepoints by penalized likelihood or by multiscale tests, and their guarantees rely on parametric assumptions or asymptotic approximations~\cite{yao1988estimating,frick2014multiscale}.
The recently introduced Conformal LOwer bound on Changepoint Count (CLOCC) scheme removes these parametric and asymptotic assumptions by returning a lower bound on the number of changepoints that holds with a user-specified probability in finite samples~\cite{hore2026distributionbound}.
Such a bound indicates the minimum number of changes that the operator must handle with high probability.
To compute it, CLOCC tests whether the sequence can contain zero, one, two, or more changepoints, and returns the smallest number that is not rejected.
A number is rejected only if every possible segmentation with that many changepoints is rejected.

In practice, observations are frequently corrupted by outliers, sensor faults, packet losses, or adversarial perturbations~\cite{li2021adversarially,steinhardt2017certified}.
The Huber model describes such corruption by replacing each observation by an outlier with a fixed probability~\cite{huber1964robust,hampel1986robust,zhang2025optimal}.
Under this model, the guarantee of CLOCC still holds, but corruption can obscure the true change signal.
Outliers that hide a single weak change, in which the adjacent segments are hard to distinguish, can cause the CLOCC lower bound to underestimate the true number.

In this paper, we develop weighted variants of CLOCC that retain its guarantee and restore the informativeness of the bound under corruption.
The main contributions are summarized as follows.

\noindent $\bullet$ We propose weighted CLOCC (W-CLOCC), which downweights observations with high classifier uncertainty separately within each segment of every candidate segmentation, and prove that W-CLOCC retains the guarantee of CLOCC.

\noindent $\bullet$ Since the best weighting depends on the typically unknown corruption level, we propose meta-learning W-CLOCC (MW-CLOCC), which fine-tunes the uncertainty model on corrupted training tasks by minimizing a differentiable surrogate of the gap between the bound and the true number of changepoints.

\noindent $\bullet$ Through experiments on a CIFAR-100 benchmark, we show that both methods raise the probability that the bound equals the true number of changepoints while maintaining the target coverage.

\section{Problem Setup}\label{sec:setup}
We study the problem of estimating the number of changepoints in a sequence, while having access only to a corrupted version of the sequence.
Our goal is to provide a lower bound on the number of changepoints that is as large as possible while retaining a probabilistic guarantee.
We build on the Conformal LOwer bound on Changepoint Count (CLOCC)~\cite{hore2026distributionbound}, which addresses the setting with noiseless observations.

Let $\widetilde{\bX} = (\widetilde{X}_1,\ldots,\widetilde{X}_n)$ denote the clean sequence, where each sample $\widetilde{X}_i$ takes values in the observation space $\mathcal{X}$.
The sequence has an unknown number $K\in\{0,\ldots,n-1\}$ of changepoints $\boldsymbol{\xi}=(\xi_1,\ldots,\xi_K)$ with $1\le\xi_1<\dots<\xi_K\le n-1$, and we set $\xi_0=0$ and $\xi_{K+1}=n$.
The changepoints divide the sequence $\widetilde{\bX}$ into $K+1$ segments, satisfying the following exchangeability condition on each segment~\cite{hore2026distributionbound}.

\begin{assumption}[Segment-wise exchangeability and independence~\cite{hore2026distributionbound}]\label{ass:exchange}
For each $l\in\{1,\ldots,K+1\}$, the clean segment $(\widetilde{X}_{\xi_{l-1}+1},\ldots,\widetilde{X}_{\xi_l})$ is exchangeable, i.e., for every permutation $\pi$ of the index set $\{\xi_{l-1}+1,\ldots,\xi_l\}$,
\begin{equation}\label{eq:seg-exch}
    (\widetilde{X}_{\xi_{l-1}+1},\ldots,\widetilde{X}_{\xi_l})
    \overset{\mathrm{d}}{=}
    (\widetilde{X}_{\pi(\xi_{l-1}+1)},\ldots,\widetilde{X}_{\pi(\xi_l)}),
\end{equation}
where $\overset{\mathrm{d}}{=}$ denotes equality in distribution.
In addition, when $K\ge 1$, the $K+1$ segments are mutually independent.
\end{assumption}

Moving beyond the setting studied in~\cite{hore2026distributionbound}, following Huber~\cite{huber1964robust}, we assume that each clean sample $\widetilde{X}_i$ is independently replaced, with probability $\varepsilon\in(0,1)$, by a noisy sample $Z_i$ drawn from a conditional distribution $Q(\cdot\mid\widetilde X_i)$ on $\mathcal{X}$.
Let $Y_1,\ldots,Y_n\overset{\mathrm{i.i.d.}}{\sim}\mathrm{Bernoulli}(\varepsilon)$ be corruption indicators with corruption level $\varepsilon$, independent of $\widetilde{\bX}$, and, given $\widetilde{\bX}$, let $Z_1,\ldots,Z_n$ be independent draws with $Z_i\sim Q(\cdot\mid\widetilde X_i)$.
The observed sequence $\bX = (X_1,\ldots,X_n)$ is then
\begin{equation}\label{eq:contam_obs_model}
    X_i = (1 - Y_i)\widetilde{X}_i + Y_i Z_i, ~ i = 1, \dots, n.
\end{equation}
The distribution $Q(\cdot\mid\widetilde x)$ can describe a transformation of the clean sample, such as additive noise or blur, and it reduces to Huber's original model~\cite{huber1964robust} when $Q(\cdot\mid\widetilde x)=Q$ does not depend on $\widetilde x$.

From the corrupted sequence $\bX$ in~\eqref{eq:contam_obs_model}, we seek a lower bound $\hat{L}_{\alpha}(\bX)$ on the number of changepoints $K$ that satisfies the finite-sample confidence guarantee
\begin{equation}\label{eq:conf_guarantee}
    \Pr\bigl(\hat{L}_{\alpha}(\bX)\leq K\bigr)\ge 1-\alpha
\end{equation}
at a user-specified level $\alpha\in(0,1)$, while making $\hat{L}_\alpha(\bX)$ as large as possible.
The probability in~\eqref{eq:conf_guarantee} is taken with respect to the distribution of the observed sequence $\bX$.

\section{Conformal Lower Bound on Changepoint Count}\label{sec:preliminaries}
In this section, we review CLOCC~\cite{hore2026distributionbound} and show that it satisfies the confidence guarantee~\eqref{eq:conf_guarantee} even when applied to the corrupted observations $\bX$.

\subsection{Review of CLOCC}
For each $k\in\{1,\ldots,n-1\}$, let $\mathcal{T}_k=\{\bt=(t_1,\ldots,t_k): 1\le t_1<\cdots<t_k\le n-1\}$ be the set of all possible $(k+1)$-segmentations of the sequence, and let $\mathcal{T}_0=\{\emptyset\}$ denote the case of no changepoint.
For each candidate segmentation $\bt\in\mathcal{T}_k$, CLOCC evaluates a ChangePoint Plausibility (CPP) score $S(\bX,\bt)$ for the observed sequence $\bX$.
A larger score means stronger evidence that $\bt$ equals the true changepoints $\boldsymbol{\xi}$.

With $t_0=0$ and $t_{k+1}=n$, the candidate $\bt$ divides the index set $\{1,\ldots,n\}$ into $k+1$ segments
\begin{equation}\label{eq:segments}
    I_l = \{t_{l}+1,\ldots,t_{l+1}\}~\text{for } l\in\{0,\ldots,k\}.
\end{equation}
Let $\Pi_{\bt}$ denote the set of permutations that act within each segment,
\begin{equation}
    \Pi_{\bt} = \{\pi\in \Pi_{n}: \pi(I_l) = I_l \text{ for } l\in\{0,\ldots,k\}\},
\end{equation}
where $\Pi_n$ is the full permutation group of $\{1,\ldots,n\}$.

If $\boldsymbol{\xi}=\bt$, the segments $I_0,\ldots,I_k$ are exactly the true segments, so permuting within them does not change the distribution of $\bX$ when the sequence $\bX$ satisfies Assumption~\ref{ass:exchange}.
CLOCC compares the CPP score of $\bX$ with those of its within-segment permutations through the conformal $p$-value
\begin{equation}\label{eq:pvalue}
    p_\bt = \frac{1}{|\Pi_\bt|}\sum_{\pi\in\Pi_\bt}\Ind\{S(\pi(\bX),\bt)\le S(\bX,\bt)\},
\end{equation}
where $\pi(\bX)=(X_{\pi(1)},\ldots,X_{\pi(n)})$ denotes the permuted sequence.
A small $p_\bt$ means that $\bX$ has a lower CPP score than most of its within-segment permutations, which is evidence against the hypothesis $\boldsymbol{\xi}=\bt$. Since enumerating $\Pi_\bt$ may be infeasible, a Monte Carlo (MC) variant, whose
$p$-value is denoted by $\hat p_\bt$, can be also used~\cite{hore2026distributionbound}.

The null hypothesis $K=k$ holds if and only if $\boldsymbol{\xi}=\bt$ for some $\bt\in\mathcal{T}_k$, so a valid $p$-value for this null is given by
\begin{equation}\label{eq:pk}
    \hat p_{(k)} = \max_{\bt\in\mathcal{T}_k} \hat p_\bt.
\end{equation}
CLOCC tests the hypotheses $k=0,1,\ldots,n-1$ in increasing order, and stops at the first $k$ for which $K=k$ is not rejected, i.e.,
\begin{equation}\label{eq:lcb}
    \hat L_\alpha(\bX) = \min\{k\in \{0,1,\ldots,n-1\} : \hat p_{(k)} > \alpha\}.
\end{equation}
If $\hat L_\alpha(\bX)>K$, then the definition~\eqref{eq:lcb} implies the inequality $\hat p_{(K)}\le\alpha$, which, by~\eqref{eq:lcb}, yields $\hat p_{\boldsymbol{\xi}}\le\alpha$ for the true changepoints $\boldsymbol{\xi}$.
Since $\hat p_{\boldsymbol{\xi}}$ is a valid $p$-value for the null hypothesis $\boldsymbol{\xi}=\bt$, the event $\{\hat L_\alpha(\mathbf X)>K\}$ has probability at most $\alpha$, concluding that the lower bound $\hat L_\alpha(\bX)$ satisfies the probabilistic guarantee~\eqref{eq:conf_guarantee} whenever $\bX$ satisfies Assumption~\ref{ass:exchange}.

\subsection{Confidence Guarantee under Corruption}
Assumption~\ref{ass:exchange} is stated only for the clean sequence $\widetilde{\bX}$, but it also holds for $\bX$ in a manner similar to \cite[Lemma 1]{yu2026conformal}.
By \cite[Thm.~6]{hore2026distributionbound} we then have the following result.

\begin{lemma}[Confidence guarantee under corruption]\label{lem:conf_guarantee}
Under Assumption~\ref{ass:exchange}, for any CPP score $S$ chosen independently of $\bX$, the CLOCC bound $\hat{L}_{\alpha}(\bX)$ in~\eqref{eq:lcb}, applied to the corrupted sequence $\bX$ in~\eqref{eq:contam_obs_model}, satisfies the confidence guarantee~\eqref{eq:conf_guarantee}.
\end{lemma}

Lemma~\ref{lem:conf_guarantee} holds regardless of the corruption level $\varepsilon$ and the conditional distribution $Q(\cdot\mid\widetilde x)$.
However, unless the CPP score is properly designed, corruption may cause the lower bound~\eqref{eq:lcb} to become excessively conservative.   We address this issue in the next section~\ref{sec:method} by weighting the CPP score according to the uncertainty of each observation.

\section{Weighted Conformal Lower Bound on Changepoint Count}\label{sec:method}
In this section, we propose weighted CLOCC (W-CLOCC), which follows the CLOCC procedure, but replaces its CPP score with a weighted score that downweights observations with high uncertainty~\cite{yu2026conformal}.
 {The weights require a quantile level matched to the corruption level, so we further propose meta-learning W-CLOCC (MW-CLOCC), which fine-tunes the uncertainty model on corrupted training tasks.}

\subsection{Weighted CPP Score}
In a manner akin to~\cite{yu2026conformal}, we first assume access to an oracle log-likelihood ratio (LLR) score, which requires known densities, and then replace these densities with a classifier to obtain the score used in practice.

\subsubsection{Likelihood-Ratio Score}
Suppose first that the samples of the $l$-th clean segment are i.i.d.\ with a known density $f_l$, $l=1,2,\ldots,K+1$~\cite{hore2026distributionbound}.
The oracle LLR score compares the log-likelihood of $\bX$ under a candidate $\bt$ with that under a reference segmentation $\hat{\boldsymbol{\xi}}=(\hat\xi_1,\ldots,\hat\xi_{\hat K})$, which is fixed without using $\bX$ as required by Lemma~\ref{lem:conf_guarantee}.
With $B_1,\ldots,B_{\hat K+1}$ denoting the blocks of $\hat{\boldsymbol{\xi}}$, the score is
\begin{align}
    S(\bX,\bt) &= \sum_{l=0}^{k}\sum_{i\in I_l(\bt)}\log f_{l+1}(X_i) - \sum_{b=1}^{\hat K+1}\sum_{i\in B_b}\log f_b(X_i), \label{eq:llr}
\end{align}
where $I_l(\bt)$ is the $l$-th segment in~\eqref{eq:segments} induced by $\bt$.

Under~\eqref{eq:contam_obs_model}, if $Q(\cdot\mid\widetilde x)$ has a density $q(\cdot\mid\widetilde x)$, a sample of the $l$-th segment has density $(1-\varepsilon)f_l+\varepsilon q_l$, where $q_l(x)=\int q(x\mid\widetilde x)f_l(\widetilde x)\,d\widetilde x$ is the density of the corrupted samples in that segment, and this density replaces $f_l$ in~\eqref{eq:llr}.
When $\mathcal{X}$ is bounded and $|\log q_l(x)|\le C_q$ for all $x$ and $l$, the logarithm of this density is at least $w_l(x)\log f_l(x)$ plus a constant that depends only on $C_q$ and $\varepsilon$, for any weight $w_l(x)\in[0,1]$~\cite[Prop.~1]{yu2026conformal}.
For sample $X_i$ in the $l$-th segment of $\bt$, i.e., $i\in I_l(\bt)$, we write $w_l(X_i)$ as $w^{\bt}(X_i)$, since the segment $l$ is determined by $i$ and $\bt$.
As in \cite{yu2026conformal}, using this lower bound in~\eqref{eq:llr}, and dropping the constant, which appears once per sample in both sums and cancels, gives the weighted score
\begin{align}
    S^{w}(\bX,\bt) &= \sum_{l=0}^{k}\sum_{i\in I_l(\bt)}w^{\bt}(X_i)\log f_{l+1}(X_i) \nonumber\\
    &~ - \sum_{b=1}^{\hat K+1}\sum_{i\in B_b}w^{\bt}(X_i)\log f_b(X_i), \label{eq:wllr}
\end{align}
where the weights $w^{\bt}(\cdot)\in[0,1]$, specified in Section~\ref{sec:weights}, ideally approximate the posterior probability that $X_i$ is clean~\cite{yu2026conformal}.

\subsubsection{Classifier-Based Score}
The weighted score~\eqref{eq:wllr} requires the densities $f_l$, which are unknown in practice.
As in the classifier-based implementation of CLOCC~\cite{hore2026distributionbound}, we instead assume access to a classifier $\hat p(c\mid x)$ whose classes $c$ are the distributions the segments may follow.
Note that, as in \cite{yu2026conformal}, the classifier is trained offline using clean labeled data that is independent of $\bX$.
When the classes are a priori equally likely, Bayes' rule gives $\hat p(c\mid x)=p(c) {f}_c(x)/p(x)$, so
\begin{equation}\label{eq:est_clf}
    \log{\hat{p}(c\mid x)}=\log{{f}_c{(x)}}+m(x),\text{ } m(x)=\log{p(c)}-\log{p(x)},
\end{equation}
where $m(x)$ does not depend on $c$, and this term cancels between the two sums of~\eqref{eq:wllr}. 

{
Since the distribution associated with each segment is unknown, we use the class that maximizes its weighted LLR to identify the corresponding segment density. Accordingly, the classifier-based weighted score is
\begin{align}\label{eq:wscore_full}
    \tilde S^{w}(\bX,\bt)
    &=
    \sum_{l=0}^{k}
    \max_c
    \sum_{i\in I_l(\bt)}
    w^{\bt}(X_i)
    \log \hat p(c\mid X_i)
    \nonumber\\
    &\quad-
    \sum_{b=1}^{\hat K+1}
    \max_c
    \sum_{i\in B_b}
    w^{\bt}(X_i)
    \log \hat p(c\mid X_i).
\end{align}
For any $\pi\in\Pi_\bt$, the first term of~\eqref{eq:wscore_full} is invariant, since $\pi$ only rearranges the observations within each candidate segment $I_l(\bt)$.
Thus, this term does not affect the comparison between $\tilde S^w(\bX,\bt)$ and $\tilde S^w(\pi(\bX),\bt)$ and can be dropped without changing the permutation $p$-values, as in CLOCC~\cite{hore2026distributionbound}. The resulting classifier-based weighted CPP score is}
\begin{equation}\label{eq:wscore}
    \hat S^{w}(\bX,\bt)
    =
    -\sum_{b=1}^{\hat K+1}
    \max_c
    \sum_{i\in B_b}
    w^{\bt}(X_i)
    \log\hat p(c\mid X_i).
\end{equation}

\subsection{Segment-Wise Uncertainty Weights}\label{sec:weights}
We assume that the classifier also provides an uncertainty signal $U_i=h(X_i)\ge 0$ for each observation, where larger values indicate higher uncertainty, as in the Posterior Network (PostNet)~\cite{charpentier2020posterior} and MC dropout~\cite{gal2016dropout}.
Since a classifier trained on clean data tends to be more uncertain on corrupted samples~\cite{yu2026conformal}, observations with a large $U_i$ should receive small weights.

Typical uncertainty levels may differ across the distributions of the segments.
Hence, extending the two side-specific thresholds of a candidate changepoint~\cite{yu2026conformal}, each segment $I_l(\bt)$ of a candidate $\bt$ receives its own threshold, given by an empirical quantile of its uncertainties,
\begin{equation}\label{eq:thr}
    \kappa_l(\bt) = \mathrm{Q}_{1-\beta}\bigl(\{U_j : j\in I_l(\bt)\}\bigr),
\end{equation}
where $\mathrm{Q}_{1-\beta}(\mathcal{S})$ returns the $\lfloor(1-\beta)|\mathcal{S}|\rfloor$-th smallest element of $\mathcal{S}$.
About a fraction $\beta$ of each segment lies above its threshold, so $\beta\in[0,1]$ should ideally match the corruption level $\varepsilon$.

For $i\in I_l(\bt)$, the hard rule keeps an observation only if its uncertainty does not exceed the threshold,
\begin{equation}\label{eq:hard}
    w^{\bt}(X_i) = \Ind\{U_i\le\kappa_l(\bt)\},
\end{equation}
and the soft rule replaces the indicator with the sigmoid function $\sigma(\cdot)$ of temperature $\lambda>0$,
\begin{equation}\label{eq:soft}
    w^{\bt}(X_i) = \sigma\Bigl(\frac{\kappa_l(\bt)-U_i}{\lambda}\Bigr),
\end{equation}
which recovers the hard rule as $\lambda\to 0$.
Since $\kappa_l(\bt)$ depends only on the uncertainties within $I_l(\bt)$, any $\pi\in\Pi_\bt$ permutes the weights together with the observations, as required to obtain~\eqref{eq:wscore}.

With $\hat p^{w}_\bt$ and $\hat p^{w}_{(k)}$ denoting the $p$-values obtained from~\eqref{eq:pvalue} and~\eqref{eq:pk} with $\hat S^{w}$ in place of $S$, W-CLOCC returns
\begin{equation}\label{eq:wlcb}
    \hat L_\alpha^{w}(\bX) = \min\{k\in \{0,1,\ldots,n-1\} : \hat p^{w}_{(k)} > \alpha\}.
\end{equation}
{Downweighting the uncertain observations restores the evidence against the candidate that leaves out a weak change, potentially lowering the maximum in~\eqref{eq:pk}.}

\subsection{Meta-Learning W-CLOCC}
W-CLOCC requires a quantile level $\beta$ that ideally matches the corruption level $\varepsilon$, which is unknown.
Moreover, a pretrained model is not trained to make $\hat L^{w}_\alpha(\bX)$ large.
We address both issues with meta-learning W-CLOCC (MW-CLOCC), which fine-tunes the uncertainty model on a collection of corrupted changepoint training tasks, using the soft rule~\eqref{eq:soft} with fixed $\beta$ and $\lambda$.
Each task is generated by~\eqref{eq:contam_obs_model} from clean data independent of $\bX$, with known changepoints and a corruption level drawn uniformly from an interval.
The goal is to minimize the average gap $K-\hat L^{w}_\alpha(\bX)$ over the tasks.

Consider a training task with $K$ changepoints and $1\le\hat L^{w}_\alpha(\bX)\le K$.
The bound~\eqref{eq:wlcb} satisfies $\hat L^{w}_\alpha(\bX)\le k$ exactly when $\hat p^{w}_{(j)}>\alpha$ for some $j\in\{1,\ldots,k\}$.
Counting the values $k\in\{1,\ldots,K-1\}$ for which this holds gives
\begin{equation}\label{eq:metaloss}
    K-\hat L^{w}_\alpha(\bX)=\sum_{k=1}^{K-1}\max_{1\le j\le k}\Ind\{\hat p^{w}_{(j)}>\alpha\}.
\end{equation}
The right-hand side is not differentiable, so MW-CLOCC replaces every indicator and maximum involved in it with a sigmoid and a softmax-weighted average, respectively.
It then minimizes the average of this smoothed gap over the tasks.

The quantile~\eqref{eq:thr} is not differentiable either, so meta-training replaces it with the smoothed quantile
\begin{equation}\label{eq:softq}
    \tilde\kappa_l(\bt) = \sum_{a\in\mathcal{A}_l} a\,\operatorname{softmax}_a\Bigl(-\frac{\rho_l(a)}{\tau_q}\Bigr),
\end{equation}
where $\mathcal{A}_l$ contains the uncertainties of segment $I_l(\bt)$ and one point above their maximum, and
\begin{equation*}
    \rho_l(a) = \sum_{j\in I_l(\bt)}\bigl(\beta\max\{a-U_j,0\}+(1-\beta)\max\{U_j-a,0\}\bigr)
\end{equation*}
is the pinball loss~\cite{park2023few}.
Since $\rho_l$ is minimized at the $(1-\beta)$-quantile, $\tilde\kappa_l(\bt)$ concentrates on candidate thresholds close to $\kappa_l(\bt)$, while evaluation uses the exact quantile~\eqref{eq:thr}.

\begin{corollary}[Validity of W-CLOCC]\label{cor:weighted}
Under Assumption~\ref{ass:exchange}, let the classifier $\hat p$, the uncertainty model $h$, and the reference segmentation $\hat{\boldsymbol{\xi}}$ be chosen independently of $\bX$.
Then, for the corrupted sequence $\bX$ in~\eqref{eq:contam_obs_model}, $\hat L^{w}_\alpha(\bX)$ in~\eqref{eq:wlcb} with the weights~\eqref{eq:hard} or~\eqref{eq:soft} satisfies the confidence guarantee~\eqref{eq:conf_guarantee}.
\end{corollary}
\begin{IEEEproof}
With $\hat p$, $h$, and $\hat{\boldsymbol{\xi}}$ fixed, $\hat S^{w}$ in~\eqref{eq:wscore}, including its weights, is a fixed function of the input sequence, and thus a CPP score chosen independently of $\bX$, so the claim follows from Lemma~\ref{lem:conf_guarantee}.
\end{IEEEproof}
By the same argument, MW-CLOCC also satisfies the confidence guarantee~\eqref{eq:conf_guarantee}.

\section{Experiments}\label{sec:experiments}

\subsection{Experimental Setup}
We evaluate the proposed methods on a CIFAR-100~\cite{krizhevsky2009learning} benchmark with sequences of length $n=500$ and $K=4$ changepoints at $\boldsymbol{\xi}=(100,200,300,400)$.
The five segments are drawn from classes 99 (worm), 77 (snail), 8 (bicycle), 55 (otter), and 47 (maple tree).
As in the corruption model~\eqref{eq:contam_obs_model}, each observation is independently corrupted with probability $\varepsilon$ by adding Gaussian noise with standard deviation $0.2$ to the normalized pixel values.
Candidate changepoints are restricted to the grid $\mathcal{G}=\{50,100,\ldots,450\}$, which contains the true changepoints.
The MC $p$-values use $M=200$ permutations, the target level is $\alpha=0.1$, and every reported value averages $625$ sequences  {unless stated otherwise}.

We use the three-block convolutional network of the CIFAR-100 experiment~\cite{hore2026conformal}, trained on one half of the CIFAR-100 training images, as a shared feature extractor.
The meta-training tasks use the other half, and the evaluation sequences use the test split, so that the network and the training tasks are independent of the evaluation sequences.
We use the grid $\mathcal{G}$ as the reference segmentation $\hat{\boldsymbol{\xi}}$.
The same reference segmentation is used by CLOCC, so that the comparison isolates the effect of the weights.

We consider two uncertainty models built on this network, each giving both the classifier $\hat p(c\mid x)$ and the uncertainty $U_i$ from the same underlying computation.
The first is PostNet~\cite{charpentier2020posterior}, which places a Dirichlet distribution on the class probabilities, with parameters that depend on per-class normalizing flows evaluated at a low-dimensional embedding of the input.
The normalized Dirichlet parameters give $\hat p(c\mid x)$, and the negative logarithm of their sum gives the uncertainty $U_i$.
We train the flows on the frozen convolutional features with the uncertain cross-entropy loss minus an entropy regularizer~\cite{charpentier2020posterior}.
The second model applies MC dropout~\cite{gal2016dropout} to the same network over $20$ stochastic forward passes.
The softmax of the averaged logits gives $\hat p(c\mid x)$, and their mutual information~\cite{houlsby2011bayesian} gives $U_i$.

For W-CLOCC, the soft rule~\eqref{eq:soft} uses $\lambda=0.1$.
For MW-CLOCC, we fix $\beta=0.7$, with $\lambda=1$ for PostNet and $\lambda=0.01$ for MC dropout, chosen by the meta-training loss.
Meta-training runs for $30$ epochs over $100$ tasks with $M=20$ permutations, changepoint
locations drawn at random on the grid, and corruption levels drawn uniformly from $[0.1,0.7]$.
The sigmoids in the $p$-values use temperature $0.5$, and the other sigmoids and the softmax-weighted averages use temperature $0.05$.
The smoothed quantile~\eqref{eq:softq} uses $\tau_q=1$.

We compare with two baselines.
CLOCC~\cite{hore2026distributionbound} uses the same score with all weights equal to one, and oracle W-CLOCC sets $w^{\bt}(X_i)=1-Y_i$ from the true corruption indicators in~\eqref{eq:contam_obs_model}, keeping each clean observation and discarding each corrupted one.

\begin{figure}[t]
    \centering
    \includegraphics[width=\linewidth]{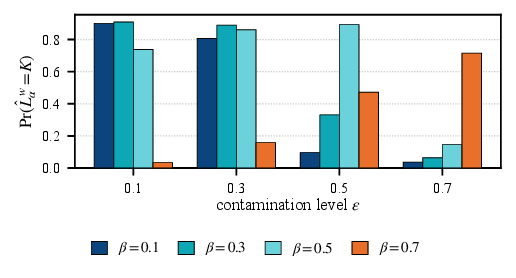}
    \caption{Probability that the W-CLOCC bound is tight, $\Pr(\hat L_\alpha^{w}(\bX)=K)$, under hard weighting with a fixed quantile level $\beta$, against the corruption level $\varepsilon$.}
    \label{fig:beta}
\end{figure}

\begin{figure}[t]
    \centering
    \includegraphics[width=\linewidth]{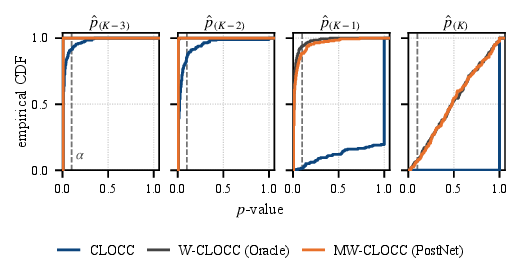}
    \caption{{Empirical CDF of the $p$-value $\hat p_{(k)}(\bX)$ for $k=K-3,\ldots,K$ at the corruption level $\varepsilon=0.7$. The value of each curve at the dashed line $\alpha$ is the fraction of sequences in which the corresponding hypothesis is rejected, and the last panel corresponds to the true count.}}
    \label{fig:cascade}
\end{figure}

\begin{figure}[t]
    \centering
    \includegraphics[width=\linewidth]{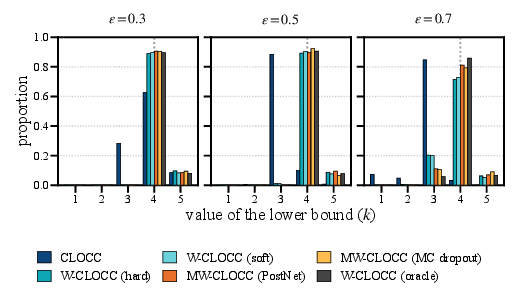}
    \caption{Distribution of the lower bound at corruption levels $\varepsilon=0.3$, $0.5$, and $0.7$, given by $\hat L_\alpha(\bX)$ for CLOCC and $\hat L_\alpha^{w}(\bX)$ for the weighted variants. The dotted line marks the tight value $K$, and values above $K$ are over-counts, whose total probability is at most $\alpha$ by the confidence guarantee~\eqref{eq:conf_guarantee}.}
    \label{fig:dist}
\end{figure}

\subsection{Results}
\textbf{Effect of the quantile level.}
Fig.~\ref{fig:beta} reports $\Pr(\hat L_\alpha^{w}(\bX)=K)$ under hard weighting for several fixed quantile levels $\beta$.
The matched choice $\beta=\varepsilon$ gives the highest probability at every corruption level except $\varepsilon=0.1$ where $\beta=0.3$ is higher by $0.008$, less than the standard error of about $0.012$ for $625$ sequences.
A mismatch is costly in both directions.
At $\varepsilon=0.7$, $\beta=0.1$ keeps too many corrupted samples and attains $0.037$, against $0.715$ for $\beta=0.7$.
At $\varepsilon=0.1$, $\beta=0.7$ discards too many clean samples and attains $0.034$.
We therefore set $\beta=\varepsilon$ for hard and soft weighting below, which assumes that $\varepsilon$ is known.

{
\textbf{$p$-values of the tested hypotheses.}
Fig.~\ref{fig:cascade} shows the empirical cumulative distribution function (CDF) of the $p$-value $\hat p_{(k)}(\bX)$ in~\eqref{eq:pk} at $\varepsilon=0.7$, computed for $k=K-3,\ldots,K$ without stopping at the first non-rejection.
The value of each curve at $\alpha$ is the fraction of the $200$ evaluation sequences in which the corresponding hypothesis is rejected.
CLOCC rejects the smaller hypotheses in most sequences, but rejects the hypothesis with $k=K-1$ in a fraction of only $0.015$.
Since the bound~\eqref{eq:lcb} returns the first hypothesis that is not rejected, CLOCC stops at $K-1$ in most sequences and does not reach the true hypothesis.
Oracle W-CLOCC and MW-CLOCC still reject the hypothesis with $k=K-1$ in fractions $0.940$ and $0.885$ of the sequences, so that their bound reaches the true number in most sequences.
}

\textbf{Distribution of the lower bound.}
Fig.~\ref{fig:dist} gives the distribution of the lower bound at three corruption levels.
For CLOCC, $\Pr(\hat L_\alpha(\bX)=K)$ drops from $0.626$ at $\varepsilon=0.3$ to $0.101$ at $\varepsilon=0.5$ and $0.032$ at $\varepsilon=0.7$, where most of the mass moves to $\hat L_\alpha(\bX)\le K-1$.
Uncertainty-based weighting raises this probability, with hard and soft weighting attaining $0.715$ and $0.718$ at $\varepsilon=0.7$, against $0.859$ for the oracle.
At the same level, MW-CLOCC raises it further without knowledge of $\varepsilon$, to $0.811$ with PostNet and $0.794$ with MC dropout.
At $\varepsilon=0.3$, MW-CLOCC matches the oracle to within the error of these estimates.
Empirical coverage is at least $0.89$ for every method, within one standard error of the target $1-\alpha=0.9$.

{
\section{Conclusion}\label{sec:conclusion}
This paper studied inference on the number of changepoints from corrupted observations, building on CLOCC~\cite{hore2026distributionbound}. 
We showed that the confidence guarantee of CLOCC is preserved even when the corrupted samples depend on the clean samples, while corruption can lower the bound below the true number by weakening the evidence against segmentations that exclude a weak change.
To address this, we proposed W-CLOCC, which downweights observations with high classifier uncertainty within each segment of every candidate segmentation while retaining the guarantee of CLOCC.
We further introduced MW-CLOCC, which fine-tunes the uncertainty model by meta-learning so that no knowledge of the corruption level is needed at test time.
Experiments on a CIFAR-100 benchmark showed that heavy corruption mainly prevents CLOCC from rejecting the hypothesis with one changepoint fewer than the true number, so that the returned bound falls below the true number.
MW-CLOCC keeps this hypothesis rejected in most sequences, and both proposed methods substantially increase the probability that the bound equals the true number while maintaining the target coverage.
Future work may extend the approach to online settings and to dependent observations within segments, and may characterize the informativeness of the bound as a function of the corruption level.

}

\section*{Acknowledgment}
{
Claude was used to improve the language of the manuscript and to assist with writing and debugging the code for the experiments in Section~\ref{sec:experiments}. The authors reviewed and revised the generated text and code and take full responsibility for the final manuscript.
}

\bibliographystyle{IEEEtran}
\bibliography{reference}

\end{document}